\documentclass[letterpaper, 10 pt, conference]{ieeeconf}

\IEEEoverridecommandlockouts

\usepackage[letterpaper, top=0.75in, left=0.625in, right=0.625in, bottom=1.04in]{geometry}

\usepackage{cite}

\usepackage{url}

\usepackage{amsmath,amssymb,amsfonts}
\usepackage{graphicx}
\graphicspath{ {./images/} }

\usepackage{tabularx, booktabs}
\usepackage{multirow}
\usepackage[footnotesize]{caption}

\usepackage{dirtytalk}

\usepackage{algorithm}
\usepackage{algorithmic}
\usepackage{footnote}

\usepackage[caption=false, font=footnotesize]{subfig}

\usepackage{etoolbox}

\usepackage{gensymb}
\usepackage{textcomp}
\usepackage{xcolor}

\def\BibTeX{{\rm B\kern-.05em{\sc i\kern-.025em b}\kern-.08em
    T\kern-.1667em\lower.7ex\hbox{E}\kern-.125emX}}
\begin{document}



\title{\vspace*{-0.2in}\LARGE \bf PTZ Camera-Based UAV Localisation Using Pretrained Siamese Visual Networks and Geometric Modelling}

\author{Xueyan Oh, Ryan Lim, Shaohui Foong, and U-Xuan Tan
\thanks{This research is supported by the National Robotics R\&D Programme Office, Singapore and Agency for Science Technology and Research (A*STAR), Singapore under its National Robotics Programme - Robotics Enabling Capabilities and Technologies (W1925d0056)}
\thanks{The authors are with the Engineering Product Development Pillar, Singapore University of Technology and Design, Singapore
        {\tt\footnotesize xueyan\_oh@sutd.edu.sg, uxuan\_tan@sutd.edu.sg}}%
}


\IEEEoverridecommandlockouts
\IEEEaftertitletext{\vspace{-1.5ex}}

\maketitle

\begin{abstract}
Accurate 3D localisation of custom UAVs in GPS-denied environments is critical for applications such as indoor inspection and infrastructure maintenance. While deep learning-based visual methods are robust in unstructured scenes, most rely on object detectors trained on large labelled datasets, limiting their applicability to custom-built UAV platforms. This paper proposes an active PTZ camera-based localisation pipeline that employs a pretrained Siamese visual network as a generic target maintenance front-end, eliminating the need for UAV-specific training data. To address the challenges introduced by dynamic pan-tilt-zoom motion, we introduce a PTZ-aware template update module that adapts the visual template to viewpoint and scale changes, improving target observability over time. Furthermore, we model the UAV as a cylinder and fuse distance estimates from its observed width and height using a particle filter, achieving improved 3D localisation accuracy over width-only approaches. Real-world experiments demonstrate robust target maintenance across different UAV appearances and achieve a 3D localisation RMSE of 0.638\,m in an unstructured environment. The system enables cost-effective deployment of fixed ground-based PTZ cameras for automated UAV monitoring and inspection in GPS-denied industrial settings without specialised motion capture infrastructure or UAV-specific training.
\end{abstract}



\section{Introduction}

Vision-based approaches are commonly used for localisation of Unmanned Aerial Vehicles (UAVs) in GPS-denied environments. On-board methods like Visual-Inertial Odometry (VIO) and optical flow increase hardware requirements and suffer from drift \cite{R3}, while off-board multi-camera solutions like OptiTrack \cite{R8} and Vicon \cite{R7} are accurate but expensive, requiring substantial infrastructure and calibration. Ground-based monocular systems, including single PTZ cameras, are more cost-effective and deployable but are typically less accurate. PTZ cameras are advantageous for their adjustable viewpoint and zoom, enabling larger tracking coverage \cite{R69,R24,R23,R65}. For example, Park et al. \cite{R69} use CNN-based detectors for real-time UAV tracking with a PTZ camera but without 3D localisation. Oh et al. \cite{R24} and Unlu et al. \cite{R23} demonstrate PTZ camera-based UAV localisation under controlled flight conditions. The ability to deploy a single PTZ camera to support 3D localisation of a known UAV makes it a practical solution for GPS-denied automated industrial inspections, structural health assessments, and maintenance of civil infrastructure \cite{uavcivil, R24}. Such applications typically involve deliberate flight trajectories and sustained visual monitoring for detailed inspection, making PTZ-based tracking a viable alternative to more complex and costly sensor setups.

UAV detection and sustained target observation are fundamental for monocular UAV localisation, and deep learning-based visual methods have shown greater robustness than traditional approaches in unstructured environments. Among marker-based methods, Oh et al. \cite{R24} train a CNN using synthetic binary images to detect a custom LED marker designed to match the UAV frame. Oh et al. \cite{R65} similarly train a CNN to detect a circular LED marker mounted beneath a UAV. Among marker-less approaches, Lai and Huang \cite{R67} use synthetic and real images to train CNNs for UAV detection and distance estimation, while Vrba and Saska \cite{R14} train a CNN on a large UAV dataset and fuse detections with depth sensors. Pavliv et al. \cite{R68} collect real images with Vicon ground truth to train a CNN for multi-UAV pose estimation. However, these approaches rely on large, target-specific datasets, limiting practicality in industrial scenarios where UAVs are often custom-built for specialised tasks.

\begin{figure}[t]
\centerline{\includegraphics[width=1.0\columnwidth]{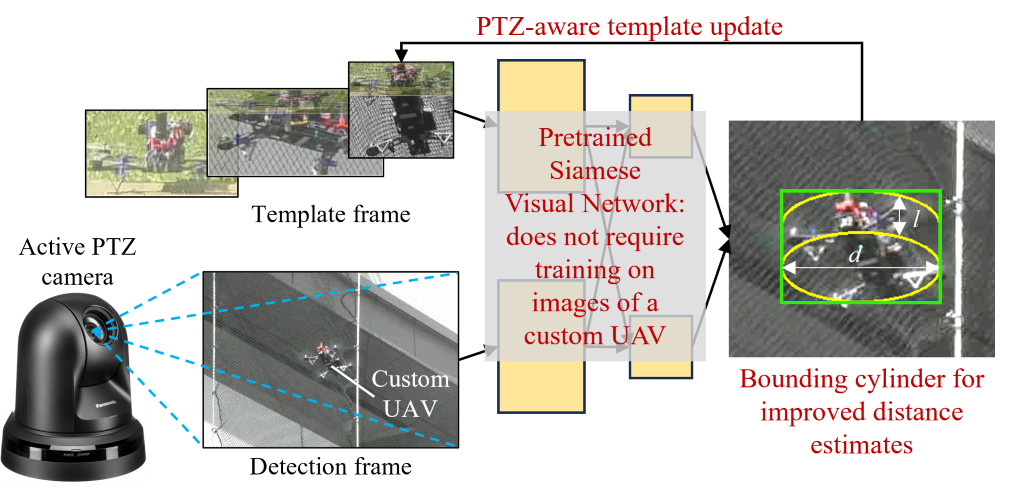}}
\vspace{-3mm}
\caption{Summary of our proposed UAV localisation system.}
\label{fig:summary}
\vspace{-7mm}
\end{figure}

To address these limitations, we propose a PTZ camera-based UAV localisation pipeline that leverages a pretrained Siamese visual network as a generic visual front-end for maintaining continuous target estimates, eliminating the need for dataset collection and network fine-tuning. Rather than focusing on high-precision object detection, the Siamese framework is used to preserve reliable target observability under changing viewpoints induced by active PTZ motion. A key challenge in such systems is target appearance variation and deformation, which can degrade visual consistency \cite{R76}. To mitigate this, we introduce a PTZ-aware template update mechanism that dynamically adapts the visual template using PTZ state information. Furthermore, we model the UAV as a cylinder and fuse multiple geometric distance measurements to improve robustness of range estimation and 3D localisation. Fig.~\ref{fig:summary} illustrates the proposed system and our main contributions are summarised as follows:

\begin{itemize}
\item We propose a PTZ camera-based pipeline for continuous target maintenance and 3D localisation of a custom UAV using a pretrained Siamese visual network, removing the need for target-specific training datasets.

\item We introduce a PTZ-aware template update module that leverages PTZ state information to adapt the visual template and maintain reliable target observability under viewpoint changes, improving localisation robustness.


\item We introduce a practical geometric formulation modeling the UAV as a cylinder, fusing distance measurements from its observed width and height via a particle filter. We validate the effectiveness of this lightweight approximation and show improved performance over width-only methods through real-world experiments.
\end{itemize}

\begin{figure*}[t]
\centering
\centerline{\includegraphics[width=1.0\textwidth]{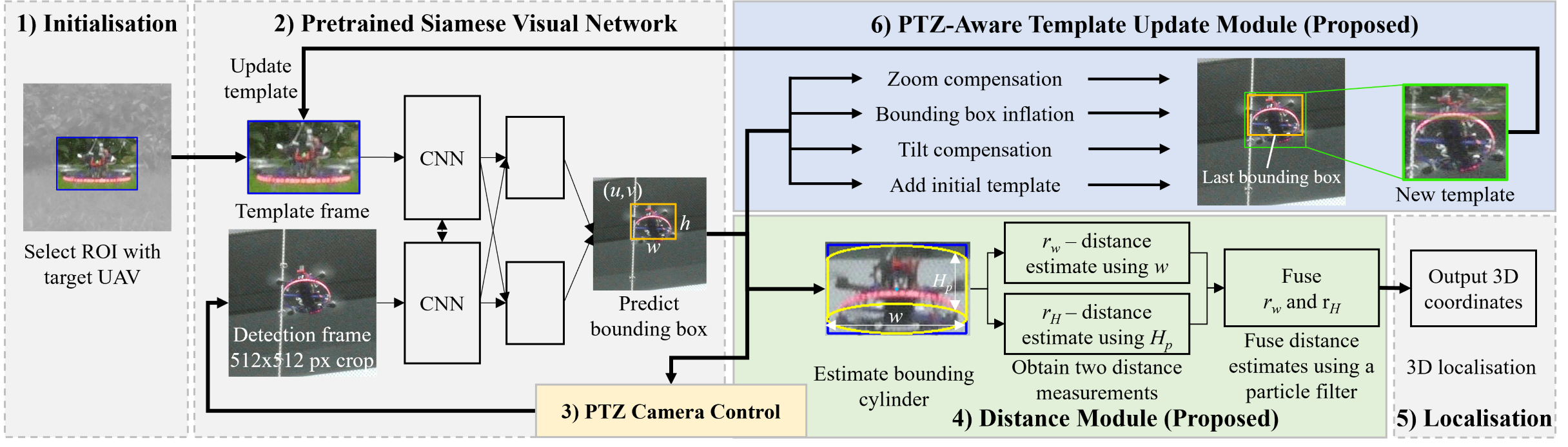}}
\vspace{-2mm}
\caption{Our proposed pipeline for PTZ camera-based 3D localisation of a custom UAV uses a pretrained Siamese visual network for continuous target maintenance. The modules are: 1) Initialisation by selecting a ROI containing the target UAV. 2) Visual front-end such as SiamRPN \cite{SiamRPN} that predicts the target bounding box. 3) PTZ control using the predicted bounding box parameters. 4) Distance estimation using a particle filter to fuse measurements from the bounding cylinder's principal height ($H_p$) and diameter ($w$). 5) 3D localisation using fused distance estimates and relative pan and tilt values. 6) PTZ-aware template update using predicted bounding boxes, cylindrical model, PTZ state, and the initial template.}
\label{fig:pipeline}
\vspace{-6mm}
\end{figure*}





\section{Related Work}

\subsection{Target Maintenance in Active Visual Systems for UAV Localisation}
Template-based Siamese visual networks are widely used as efficient visual front-ends for maintaining target estimates over time \cite{SiamRPN,SiamMask,siamesetransfpy}, leveraging similarity learning between an initial target template and subsequent frames \cite{R73}. However, viewpoint, scale, and appearance changes often degrade template consistency, leading to drift or target loss, particularly in active vision systems involving camera motion and zoom \cite{R73}. In UAV applications, Siamese-based methods have mainly focused on 2D target following and anti-UAV observation \cite{R76,R77,R78}, with limited use for monocular 3D localisation using PTZ cameras. While 3D Siamese tracking approaches using point clouds or RGB-D data have been explored \cite{R82,R83,R84}, they rely on depth sensing unavailable in monocular PTZ setups. Zhang et al. \cite{R75} employ Siamese tracking to assist onboard VIO drift correction rather than for direct off-board localisation.

Recent active visual systems adapt camera motion to maintain target observability through reinforcement learning \cite{RL_PTZ_Neurocomputing2025} or predictive PTZ control \cite{PTZ_Control_Prediction}. These approaches improve robustness but typically depend on detection-based pipelines instead of pretrained visual similarity networks.

In contrast, we integrate a pretrained Siamese visual network as a generic target maintenance module within an active PTZ-based monocular localisation system, and introduce a PTZ-aware template update strategy to preserve reliable observability under dynamic viewpoint changes.

\subsection{Spherical VS Cylindrical UAV Models}\label{sphericalvscylindrical}
Spherical models are commonly used for UAV localisation due to their simplicity, defined by a single parameter: the diameter. Many approaches estimate UAV distance using only the detected width, effectively applying a spherical model \cite{R23}. For instance, Vrba and Saska \cite{R14} use a CNN to detect a UAV and estimate its distance by the bounding box width, while Oh et al. \cite{R24} predict the diameter of an LED marker to estimate altitude. Similarly, other methods rely on circular LED markers for distance estimation \cite{R63,R65}. Recent work has also explored geometry-based scale recovery for monocular UAV depth estimation, addressing scale ambiguity by leveraging geometric constraints and motion cues \cite{Zhang2024MonocularDepth}.
In contrast, cylindrical models replace complex UAV geometry with a simplified cylinder, as used in robotics to model manipulator arms \cite{R79} or for UAV collision avoidance \cite{R80,R81}. Chen and Liu \cite{R85} use a cylindrical model to account for UAV downwash in path planning. We propose using a cylindrical model for UAV localisation from a ground-based PTZ camera, estimating both width and height for more accurate 3D localisation.

\section{Proposed Localisation Pipeline}

\subsection{Overview of Localisation Pipeline}
We propose an active PTZ camera-based pipeline for continuous visual target maintenance and 3D localisation of a custom UAV. The system integrates a pretrained Siamese visual front-end with PTZ-aware control and geometry-based distance estimation to sustain reliable target observability under dynamic viewpoint changes. The pipeline consists of: 1) initialisation by selecting a Region of Interest (ROI) containing the UAV; 2) a Siamese Visual Network module that maintains a bounding box estimate of the target using a pretrained Siamese network; 3) PTZ camera control to actively centre and scale the target within the field of view; 4) a Distance Module that estimates a bounding cylinder and fuses multiple range measurements using a particle filter (5); and 6) a PTZ-Aware Template Update Module that adapts the visual template to preserve target appearance consistency. An overview is shown in Fig.~\ref{fig:pipeline}.

\subsection{Siamese Visual Network Module}\label{Siamesetracking}
We employ SiamRPN \cite{SiamRPN} as a pretrained Siamese visual front-end for continuous target maintenance due to its robustness and real-time performance \cite{R70}. The network extracts feature embeddings from an initial template and a cropped detection frame, which are processed by a region proposal network to estimate the target bounding box $(u,v,w,h)$ and similarity score. Importantly, the pretrained model is used directly without any fine-tuning or target-specific training data. The system is initialised by selecting an ROI around the UAV in the first frame. For inspection scenarios, the UAV can be reasonably assumed to be initially stationary, allowing simple manual centering before tracking begins. At each timestep, a $512 \times 512$ pixel crop centred on the predicted bounding box is used as the detection frame to maintain consistent scale and computational efficiency.

\subsection{PTZ Camera Control}
The localisation system uses a Panasonic AW-HE40H PTZ camera with programmable pan, tilt, and zoom. The camera is calibrated to obtain the horizontal field-of-view (HFOV) at eight discrete zoom levels, ranging from $54^{\circ}$ to $8.59^{\circ}$, following a procedure similar to \cite{R65}. Zoom is actively adjusted to maintain the target within an optimal image scale by increasing the zoom level when $max(w,h)\leq150$ pixels and decreasing it when $max(w,h)>300$ pixels. A minimum two-second interval between zoom changes and a Butterworth filter are applied to smooth HFOV transitions. Proportional pan-tilt control is used to continuously centre the target within the image.

\subsection{Distance Module and 3D Localisation}\label{distance}
We model the target UAV as a cylinder, assuming its average width and height can be easily measured as the UAV is deployed by the user. Unlike spherical models, which estimate size using only diameter \cite{R14, R23}, cylindrical models use both diameter and height, providing more detail. While the diameter is estimated from the bounding box width, height estimation is more challenging due to changes in viewpoint and cylinder orientation from the image plane.

\begin{figure}[t]
\centerline{\includegraphics[width=1.0\columnwidth]{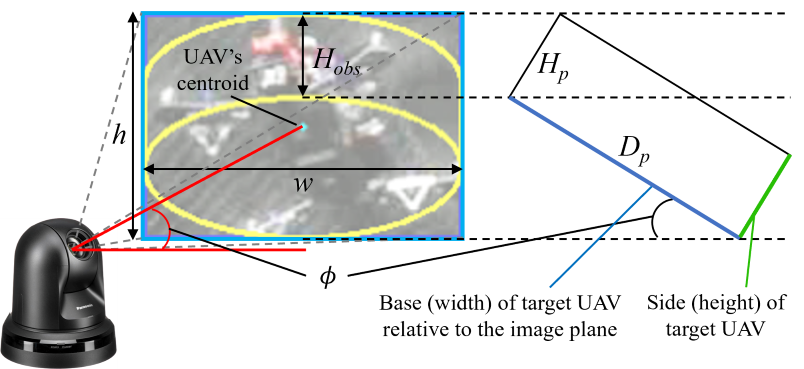}}
\vspace{-1mm}
\caption{We model the UAV as an upright cylinder with its base parallel to the ground, using orthographic projection. As the UAV flies above the PTZ camera, a vertical angle $\phi$ forms between its centroid, the image sensor, and ground. the UAV appears as a tilted cylinder, with bounding box dimensions $w$ (width) and $h$ (height) and $H_{obs}$ as the observed height. $H_p$ and $D_p$ are the cylinder’s principal height and diameter in pixels.}
\label{fig:cylindrical_model}
\vspace{-2mm}
\end{figure}


\textit{1) Estimating cylindrical height:} 
Assuming the UAV moves slowly (about 1ms\textsuperscript{-1}, such as for an inspection task) and maintains a base parallel to the ground, we approximate it as a cylinder with a generally upright orientation. The principal height $H_p$ of the UAV's bounding cylinder depends only on the distance from the camera and is independent of the UAV's orientation relative to the image plane. The observed height in pixels, $H_{obs}$, is the orthographic projection of its side onto the image plane at angle $\phi$. $H_p$ can be estimated as a function of the vertical angle $\phi$ between the UAV's centroid, the image sensor's centre, and the ground plane Fig.~\ref{fig:cylindrical_model}. The angle $\phi$ can be obtained using:

\begin{equation}
\phi = \phi_{cam}+\phi_v,
\label{eq:phi}
\end{equation}

where $\phi_{cam}$ is the PTZ camera's tilt, and $\phi_v$ is the vertical angle derived from vertical pixel displacement, $\Delta{v}$, between the centre of the predicted bounding box and frame centre:

\begin{equation}
\phi_v = \arctan{[2\Delta{v}\tan{(VFOV/2)}]},
\label{eq:phi_v}
\end{equation}

where VFOV is the vertical FOV of the camera. The predicted bounding box's height, $h$, can be expressed as:

\begin{equation}
h = H_p\cos{\phi} + D_p\sin{\phi}.
\label{eq:h}
\end{equation}

As the ratio $\frac{D_p}{H_p}$ equals the UAV's metric width-to-height ratio, $\frac{W_{UAV}}{H_{UAV}}$, we can express $D_p$ using $H_p$ and obtain:


\begin{equation}
H_p = \frac{h}{\cos{\phi}+\frac{W_{UAV}}{H_{UAV}}\sin{\phi}}.
\label{eq:H_p}
\end{equation}

Obtaining $H_p$ independent of $w$ allows using it as a separate measurement of the UAV's distance from the camera.


\setlength{\textfloatsep}{2pt}
\begin{algorithm}[t]
\caption{Summary of Particle Filter for Fusing Distance}
\begin{algorithmic}[1]
\STATE\textbf{Initialisation: } Initialise sample set using $\mathcal{N}(r_{w,0}, 1.0)$, where $r_{w,0}$ can be obtained using $w$ from the initial selected bounding box and Equation~\ref{eq:distances}
\STATE\textbf{Prediction: } Draw predicted samples of 1000 particles with Gaussian noise: $\sigma_r$ = 0.75
\STATE\textbf{Update: } Compute particle weights using distance measurements $r_w$ and $r_H$ and Equations~\ref{eq:rbf} and \ref{eq:epsilon}
\STATE Obtain fused distance estimate $r_f$ by normalising weights and summing weighted particles
\STATE\textbf{Resampling: } Systematic resampling \cite{R58} of particles
\end{algorithmic}
\label{alg:pfilter}
\end{algorithm}

\textit{2) Fusing Two Distance Measurements:} We fuse two distance measurements, $r_w$ and $r_H$, based on $w$ and $H_p$:

\begin{equation}
\begin{split}
r_w = \frac{W_{UAV}P_{hor}}{2w}\cot({\frac{HFOV}{2}}) \\
r_H = \frac{H_{UAV}P_{ver}}{2H_p}\cot({\frac{VFOV}{2}}),
\label{eq:distances}
\end{split}
\end{equation}

where $P_{hor}$ and $P_{ver}$ are camera's pixel resolutions. We use a SIR particle filter \cite{R57} for its flexibility and ease of implementation to fuse the two distance measurements. Algorithm~\ref{alg:pfilter} summarises our particle filter. We take the weighted sum of the distance of $r_w$ and $r_H$ from each particle, $\varepsilon_t$, by defining the radial basis function (RBF) as:

\begin{equation}
RBF(r_{w,t},r_{H,t},\mathrm{x}_t^i) = \exp(-\frac{\varepsilon_t}{2\sigma^2}),
\label{eq:rbf}
\end{equation}

where $\mathrm{x}_t^i$ refers to each particle at time $t$, $\sigma=1.0$, and:

\begin{equation}
\varepsilon_t = \lambda\|r_{w,t}-\mathrm{x}_t^i\|^2 + (1-\lambda)\|r_{H,t}-\mathrm{x}_t^i\|^2,
\label{eq:epsilon}
\end{equation}

where $\lambda=0.75$ is experimentally determined, giving more weight to distance measurements from the cylinder's width.

\textit{3) 3D Localisation:} We obtain $\theta$, about the $z$-axis, using:

\begin{equation}
\theta = \theta_{cam}+\theta_u,
\label{eq:theta}
\end{equation}

where $\theta_{cam}$ is the PTZ camera's pan angle, and $\theta_u$ is the angle from the horizontal pixel distance $\Delta{u}$, calculated as:


\begin{equation}
\theta_u = \arctan{[2\Delta{u}\tan{(HFOV/2)}]}.
\label{eq:theta_u}
\end{equation}

We use a 1st order low-pass Butterworth filter with 1 Hz cutoff frequency to smooth $\phi$ and $\theta$ before converting spherical ($\phi, \theta, r_f$) to Cartesian coordinates for 3D localisation.

\setlength{\textfloatsep}{2pt}
\begin{algorithm}[t]
\caption{PTZ-Aware Template Update}
\begin{algorithmic}[1]
\STATE \textbf{Input:} Video frame $V$, bounding box (BB) parameters ($x, y, w, h$), similarity score $s$, last zoom time $t_{zoom}$, pan-tilt changes $\Delta\theta_{cam}$, $\Delta\phi_{cam}$, initial template $T_0$, principal height $H_p$, frame count $N$
\STATE \textbf{Output:} Updated template $T_{t+1}$
\IF{$s > 0.9$} 
    \IF{zoom-in and $(t - t_{zoom}) > 0.5s$} 
        \STATE Apply Zoom Compensation: $w_T, h_T = \mu_t w, \mu_t h$ 
    \ELSIF{$\lvert\Delta\theta_{cam}\lvert + \lvert\Delta\phi_{cam}\lvert > 0$ and $N \geq 10$}
        \STATE Bounding Box Inflation: $w_T, h_T = 1.02w, 1.02h$
        \IF{$\Delta\phi_{cam} > 0$}
            \STATE Apply Tilt Compensation: $h_T = 1.1h$
        \ENDIF
        \STATE Recentre BB along $x$: $x_T = x - \frac{w_T - w}{2}, y_T = y$
    \ENDIF
    \STATE Update Template: $T_{t+1} = \text{Crop}(V, x_T, y_T, w_T, h_T)$
    \STATE Resize Initial Template: $T_{0,r} = \text{Resize}(T_0,w_T,h_{T_{0,r}})$, where $h_{T_{0,r}} = h_T(H_{obs}/h)$ and $H_{obs}=H_p\cos{\phi}$
    \STATE Weighted Addition: $\text{For } y < H_{0,r}: T_{t+1}(x_T, y_T) = \alpha T_{0,r}(x_T, y_T) + (1-\alpha) T_{t+1}(x_T, y_T)$, $\alpha=0.2$
\ENDIF
\end{algorithmic}
\label{alg:templateupdate}
\end{algorithm}

\subsection{PTZ-Aware Template Update Module}\label{templateupdate}
Active PTZ motion introduces substantial variations in the target UAV's scale and appearance, potentially degrading similarity-based target maintenance. To address this, we propose four template update strategies: 1) zoom compensation; 2) bounding box inflation; 3) tilt compensation; and 4) incorporating the initial template. These updates prioritise slightly overestimating the target region to reduce feature loss.

\textit{1) Zoom Compensation:} Following a zoom-in operation, the target's apparent size increases abruptly. We scale the predicted bounding box $(w,h)$ by

\begin{equation}
\mu_t = k \frac{\tan(HFOV_{t-1})}{\tan(HFOV_{t})}, \quad k=0.88,
\end{equation}

to compensate for this effect while keeping the bounding box centre fixed. This adjusted region is used to crop the video frame for the next template.

\begin{figure}[t]
\centerline{\includegraphics[width=1.0\columnwidth]{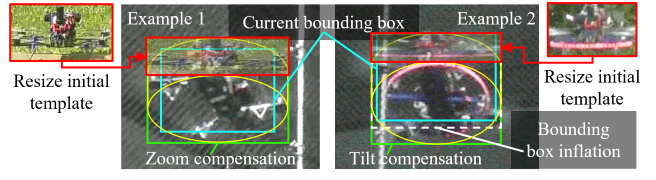}}
\vspace{-3mm}
\caption{Visualisation of proposed PTZ-aware template update techniques using two examples. Zoom compensation, bounding box inflation, and tilt compensation are applied when their respective PTZ conditions are met. The initial ground truth template is resized based on the bounding cylinder's (yellow) observed height and a weighted portion of it is added as the last step of every template update to increase the template's robustness to drift. A higher weight is used for the initial template in this figure for illustrative purposes. The green, outermost box represents each final updated template.}
\label{fig:templateupdate}
\vspace{-0mm}
\end{figure}

\textit{2) Bounding Box Inflation:} To account for minor shifts from camera motion, the bounding box is inflated by 2\% when pan-tilt changes occur, the frame count since the last update exceeds 10, and the similarity score is above 0.9.

\textit{3) Tilt Compensation:} When the camera tilts upward, more of the UAV's underside becomes visible. In such cases, the bounding box height inflation is increased from 2\% to 10\%, capturing additional features for the template.

\textit{4) Incorporating Initial Template:} To mitigate drift, a weighted portion ($\alpha=0.2$) of the initial template is added to the upper $H_{obs}$ region of the updated template, where $H_{obs}=H_p \cos \phi$ approximates the UAV's visible side. This ensures persistent representation of side-view features despite viewpoint changes.

Each technique is conditionally applied after bounding box prediction and 3D localisation. The complete algorithm is summarised in Algorithm~\ref{alg:templateupdate} and visualised in Fig.~\ref{fig:templateupdate}.

\section{Experiment and Results}
\begin{figure}[t]
\centerline{\includegraphics[width=1.0\columnwidth]{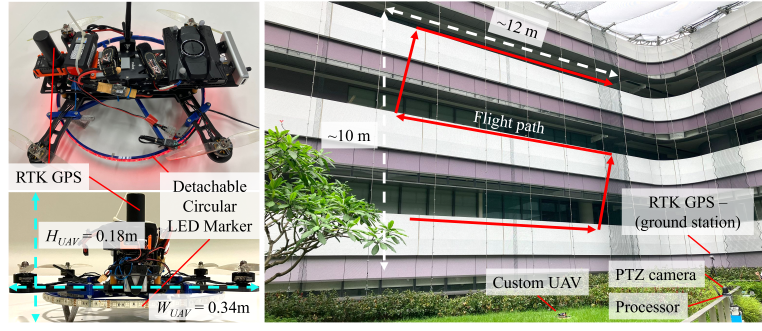}}
\vspace{-2mm}
\caption{\textit{Left}: Custom UAV used for evaluation, with and without its LED marker attachment. \textit{Right}: Experimental setup within a netted drone arena.}
\label{fig:expsetup}
\vspace{-1mm}
\end{figure}

Our experimental setup consists of a ground-based PTZ camera and a Nvidia RTX 1650Ti GPU to run our proposed localisation pipeline. Our system has an overall localisation frequency of about 8 Hz, limited by the control latency of the industrial PTZ camera. We use a custom UAV with an average width of about 0.34 m ($W_{UAV}$) and height of 0.18 m ($H_{UAV}$). To evaluate the performance of our proposed method in different UAV target maintenance and localisation scenarios, we conduct real-world experiments using two configurations of a custom UAV, one with more distinctive features using a LED marker attached to its underside, and one without the LED marker representing a custom UAV with less distinctive features. Fig.~\ref{fig:expsetup} shows the custom UAV and our experimental setup within an outdoor netted drone arena. Each experiment involves manually piloting the UAV (at about 0.5 to 1.5 ms\textsuperscript{-1}) in an S-shaped path along one face of a building (simulating an inspection task as a possible application), with the PTZ camera tracking the UAV. RTK GPS is only for ground truth.

\begin{table}[t]
\vspace{-1mm}
\begin{center}
\begin{tabularx}{1.0\columnwidth}{m{2.6cm} m{1cm} m{1.7cm} m{0.7cm} m{0.7cm}}
\hline
 \centering Approach & \centering Requires dataset & \centering Target (custom UAV) & \centering Preci-sion & \centering \arraybackslash Recall \\
\hline
 \multirow{2}{2.6cm}{\centering UAV detector \cite{roboflow_uav}} & \multirow{2}{1cm}{\centering No} & \centering LED marker & \centering 92.5\% & \centering \arraybackslash 8.9\% \\
 & & \centering No marker & \centering 79.2\% & \centering \arraybackslash 4.8\% \\
\hline
 \multirow{2}{2.6cm}{\centering LED marker detector \cite{R65}} & \multirow{2}{1cm}{\centering Yes} & \centering LED marker & \centering 100\% & \centering \arraybackslash 100\% \\
 & & \centering No marker & \centering - & \centering \arraybackslash - \\
\hline
 \multirow{2}{2.6cm}{\centering SiamRPN + linear template update} & \multirow{2}{1cm}{\centering No} & \centering LED marker & \centering 100\% & \centering \arraybackslash 100\% \\ & & \centering No marker & \centering 100\% & \centering \arraybackslash 65.5\% \\
\hline
 \multirow{2}{2.6cm}{\centering SiamRPN + PTU (proposed)} & \multirow{2}{1cm}{\centering No} & \centering LED marker & \centering 100\% & \centering \arraybackslash 100\% \\ & & \centering No marker & \centering 100\% & \centering \arraybackslash 100\% \\
\hline
\end{tabularx}
\end{center}
\vspace{-3mm}
\caption{Comparison of target maintenance performance for PTZ-based localisation of a custom UAV under different visual front-ends. Precision and recall here indicate availability of a usable target estimate for localisation.}
\label{tab:detections}
\end{table}

\begin{figure*}[t]
\centering
\centerline{\includegraphics[width=0.9\textwidth]{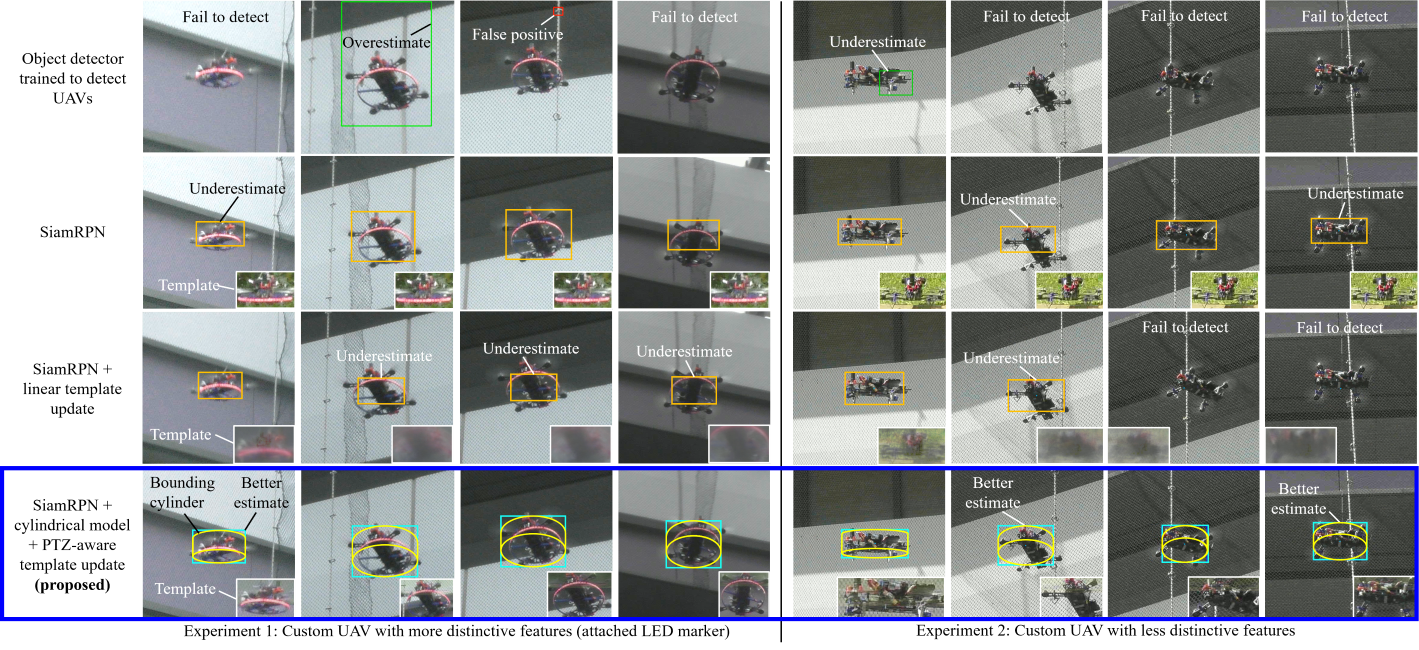}}
\vspace{-2mm}
\caption{Comparison of target maintenance and bounding box predictions across two experiments using different approaches to localise a custom UAV: one with more distinctive features (attached LED marker) and one with less distinctive features. Examples are shown in increasing frame order from left to right. \textit{(Top)} The generic UAV detector \cite{roboflow_uav} exhibits multiple failure modes, likely due to the custom UAV’s appearance being under-represented during training. \textit{(Second row)} Pretrained SiamRPN \cite{SiamRPN} maintains the target more reliably than the UAV detector but consistently underestimates bounding box height when the UAV orientation deviates from the initial template. \textit{(Third row)} Pretrained SiamRPN with linear template update suffers from progressive template degradation, resulting in underestimated bounding box dimensions and frequent target loss. \textit{(Bottom)} Pretrained SiamRPN with the proposed cylindrical model (CM) and PTZ-aware template update (PTU) maintains reliable target observability and produces the most accurate bounding box predictions.}
\label{fig:detections}
\vspace{-4mm}
\end{figure*}

\subsection{Target Maintenance Performance}

\textit{1) Quantitative Evaluation:} We evaluate target maintenance using our approach, which combines a pretrained SiamRPN, Cylindrical UAV Model (CM), and PTZ-aware Template Update (PTU), against three baselines: a) a generic UAV detector trained on 8000+ images \cite{roboflow_uav}; b) a CNN trained to detect a circular LED marker \cite{R65}; and c) a pretrained SiamRPN with standard linear template update \cite{R73}, where the current template is updated via weighted interpolation (weight=0.01 \cite{cfnet}).

Detections with a bounding box side greater than 50 pixels (expected UAV size: 150–300 pixels) are counted as true positives (TP), smaller detections as false positives (FP), and missed targets as false negatives (FN). Precision and recall are computed as $TP/(TP+FP)$ and $TP/(TP+FN)$, respectively.

Table~\ref{tab:detections} shows that SiamRPN-based approaches outperform the generic UAV detector, whose recall is limited by the custom UAV's features being under-represented in training. The LED marker detector achieves 100\% detection but requires task-specific training. Our method achieves 100\% precision and recall in both experiments, demonstrating robust target maintenance under dynamic PTZ motion. In contrast, SiamRPN with linear template update suffers from low recall, highlighting the importance of PTZ-aware template updates and cylindrical modelling for continuous observability rather than exact bounding box alignment.

\textit{2) Qualitative Evaluation:} Fig.~\ref{fig:detections} illustrates representative success cases and failure modes for the evaluated approaches. Our proposed method (SiamRPN+CM+PTU) consistently maintains accurate target observations despite not being trained on the custom UAV and effectively mitigates template drift under PTZ motion. In contrast, the generic UAV detector exhibits frequent false detections and missed targets, indicating limited robustness to custom UAV appearances. 

Among SiamRPN-based methods, linear template update performs poorly due to gradual loss of discriminative features, often leading to target loss for UAVs with less distinctive appearance. While the original SiamRPN without template update maintains tracking continuity, it systematically underestimates the bounding box height, as underside features introduced by PTZ tilt are absent from the static template. These results highlight the importance of PTZ-aware template adaptation for reliable target maintenance.

\begin{figure}[H]
\centerline{\includegraphics[width=1.0\columnwidth]{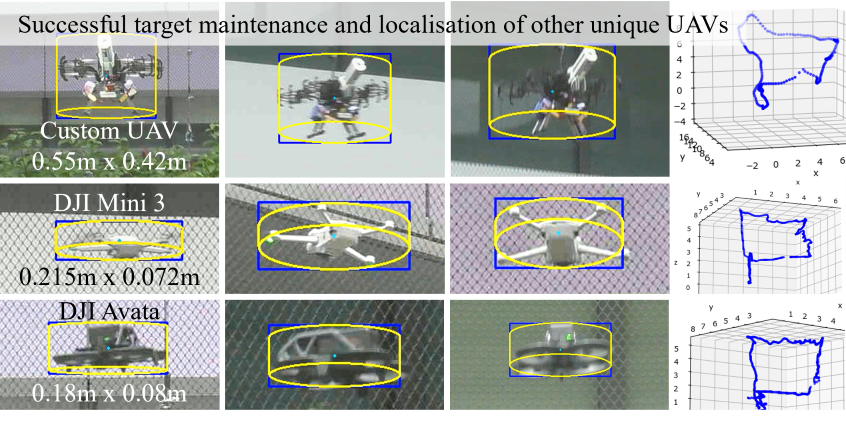}}
\vspace{-2mm}
\caption{Generalisation performance of the proposed approach (SiamRPN+CM+PTU) on UAVs with different sizes and appearances. \textit{Left three of each row}: Sample detections along manually piloted square trajectories. \textit{Right-most of each row}: Corresponding 3D localisation results over the full flight paths, demonstrating consistent target maintenance across UAV types.}
\label{fig:diff_uav}
\vspace{-3mm}
\end{figure}

\textit{3) Robustness to Different UAVs:} To evaluate generalisation, we further test our approach on three UAVs of different sizes and visual characteristics following manually piloted square trajectories. As shown in Fig.~\ref{fig:diff_uav}, our system successfully maintains tracking and localisation for all UAVs without retraining or parameter adjustment, demonstrating robustness to appearance and scale variations.

\vspace{-3mm}

\subsection{3D Localisation}
To evaluate our proposed method, we conduct several comparisons using the original SiamRPN with combinations of using the bounding box's width for width-based distance estimates (W), our proposed PTZ-aware template update (PTU), and fused width-and-height-based distance estimates (WH). All width-based distance estimates also essentially represent the use of a spherical model (with examples in section \ref{sphericalvscylindrical}) and are calculated using $r_w$ in Equation~\ref{eq:distances} and smoothed using a 1st order Butterworth filter with a cutoff frequency of 1 Hz. We present quantitative results in Table~\ref{tab:locmarker}. When comparing approaches using width-based distance estimates (SiamRPN+W and SiamRPN+PTU+W), the use of our proposed PTU module does not result in substantial changes in performance. On the other hand, our proposed SiamRPN+PTU+WH improves both median and RMSE by over 34\% for distance estimates and over 26\% in 3D localisation when tested on the custom UAV with more distinctive features, compared to using SiamRPN+PTU+W. Comparing results using the same two approaches tested on the custom UAV with less distinctive features also show improvements in median and RMSE by over 56\% for distance estimates and over 54\% for 3D localisation error. While the 3D RMSE ranging from 0.638m to 0.957m may seem high for drone applications, our system is easy to deploy and can be used to support defect localisation in inspection applications or as a complementary source of localisation data to reduce drift when fused with onboard sensors.



\begin{table}[t]
\vspace{-1mm}
\begin{center}
\begin{tabularx}{1.0\columnwidth}{m{3.3cm} m{0.8cm} m{0.8cm} m{0.8cm} m{0.8cm}}
\hline
\centering Approach & \centering Median (r)/m & \centering RMSE (r)/m & \centering Median (3D)/m & \centering\arraybackslash RMSE (3D)/m\\
\hline
\multicolumn{5}{c}{{Custom UAV with more distinctive features (attached LED marker)}} \\
\hline
\centering SiamRPN\cite{SiamRPN}+W & \centering 0.491 & \centering 1.005 & \centering 0.552 &\centering\arraybackslash 1.029 \\
\centering SiamRPN+PTU+W (Ours) & \centering 0.590 & \centering 0.915 & \centering 0.630 &\centering\arraybackslash 0.940 \\
\centering SiamRPN+PTU+WH (Ours) & \centering \textbf{0.367} & \centering \textbf{0.597} & \centering \textbf{0.466} &\centering\arraybackslash \textbf{0.638} \\
\hline
\multicolumn{5}{c}{{Custom UAV with less distinctive features}} \\
\hline
\centering SiamRPN\cite{SiamRPN}+W & \centering 2.005 & \centering 1.974 & \centering 2.023 &\centering\arraybackslash 1.992 \\
\centering SiamRPN+PTU+W (Ours) & \centering 1.847 & \centering 2.096 & \centering 1.861 &\centering\arraybackslash 2.110 \\
\centering SiamRPN+PTU+WH (Ours) & \centering \textbf{0.468} & \centering \textbf{0.918} & \centering \textbf{0.574} &\centering\arraybackslash \textbf{0.957} \\
\hline
\end{tabularx}
\end{center}
\vspace{-2mm}
\caption{Results from experiments with a custom UAV, comparing errors in distance (r) estimates and localisation using our methods and a baseline.}
\vspace{-1mm}
\label{tab:locmarker}
\end{table}

\begin{figure}[t]
\vspace{-3mm}
\centerline{\includegraphics[width=1.0\columnwidth]{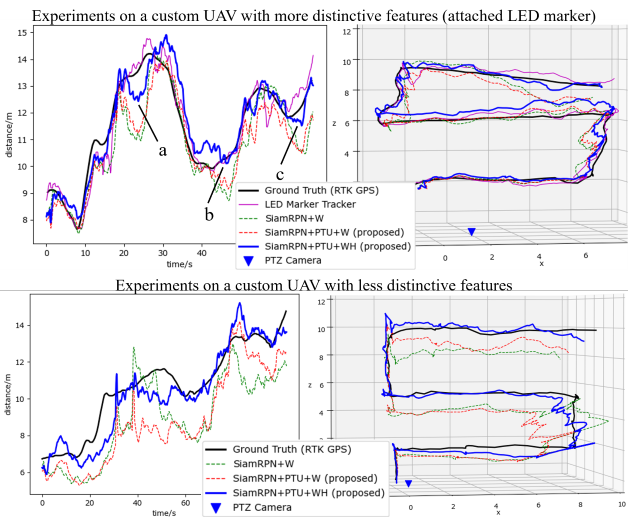}}
\vspace{-1mm}
\caption{Plots from experiments on a custom UAV \textit{(top)} with an attached LED marker and \textit{(bottom)} without any marker. \textit{(Left)} Distance estimates and \textit{(right)} 3D localisation. Our proposed approach (blue) using PTU and fusing distance measurements (WH) obtained from both the estimated cylindrical width and height reduces large distance errors (a,b,c) and achieves better distance and 3D estimates compared to approaches only using the width (W). When using the custom UAV attached with the LED marker, we also achieve comparable results to a LED marker detector \cite{R65} (purple).}
\label{fig:all_plots}
\vspace{-0mm}
\end{figure}

Plots of distance estimates and 3D localisation are shown in Fig.~\ref{fig:all_plots}. While the results of SiamRPN+W and SiamRPN+PTU+W appear similar, Our proposed SiamRPN+PTU+WH (blue) effectively reduces most of the large distance errors and obtains closer distance and 3D localisation estimates to the ground truth in all experiments. This shows that our approach using fused distance estimates is more robust to noise than the width-based approaches. When using the custom UAV with the LED marker, our proposed approach obtains comparable performance to a method trained to detect the LED marker \cite{R65} (purple), without requiring training on images of the target.

\section{Conclusion}
This paper presents an active PTZ camera-based UAV localisation system that leverages a pretrained Siamese visual network for continuous target maintenance, without UAV-specific training data. To handle viewpoint and scale variations introduced by PTZ motion, we propose a PTZ-aware template update strategy that mitigates template drift and preserves reliable target observability. By modelling the UAV as a cylinder and fusing width- and height-based distance estimates within a particle filter framework, our approach improves 3D localisation accuracy over conventional width-only spherical models. Extensive real-world experiments demonstrate superior target maintenance and localisation performance compared to detection-based and standard Siamese tracking baselines, as well as robustness across UAVs with varying appearances and sizes. By reducing infrastructure requirements and removing the need for UAV-specific training, the proposed approach supports scalable ground-based localisation for automated inspection in GPS-denied environments. Future work will explore sensor fusion with additional ranging modalities or omnidirectional vision to further enhance accuracy and robustness.

\bibliographystyle{./bibliography/IEEEtran}
\bibliography{./bibliography/main}

\end{document}